\documentclass[letterpaper]{article} 
\usepackage{aaai2027}  
\usepackage[hyphens]{url}  
\usepackage{graphicx} 
\usepackage{natbib}  
\usepackage{caption} 
\usepackage{algorithm}
\usepackage{algorithmic}

\usepackage{amssymb}
\usepackage{amsmath}
\usepackage{multirow}
\usepackage{booktabs}
\usepackage{array}

\usepackage{newfloat}
\usepackage{listings}
\DeclareCaptionStyle{ruled}{labelfont=normalfont,labelsep=colon,strut=off} 
\floatstyle{ruled}
\newfloat{listing}{tb}{lst}{}
\floatname{listing}{Listing}

\usepackage{booktabs}

\title{Transferable Base Learning with Class-generic Representations for Incremental Few-Shot Semantic Segmentation}
\author{
    Sujun Sun\textsuperscript{\rm 1, \rm 2},
    Mingwu Ren\textsuperscript{\rm 1, \rm 2},
    Haofeng Zhang\textsuperscript{\rm 1, \rm 2, }\thanks{Corresponding Author.}\\
}
\affiliations{
    \textsuperscript{\rm 1}School of Computer Science and Engineering, Nanjing University of Science and Technology, China\\
    \textsuperscript{\rm 2}State Key Laboratory of Intelligent Manufacturing of Advanced Construction Machinery, China\\

    \{egg, renmingwu, zhanghf\}@njust.edu.cn

}

\begin{document}

\maketitle

\begin{abstract}
Incremental Few-shot Semantic Segmentation (IFSS) aims to continually extend a segmentation model to novel classes using only a few annotated samples while preserving previously learned knowledge. Recent IFSS methods have achieved significant progress by exploiting the stable semantic priors of vision-language models. However, they mainly focus on catastrophic forgetting and few-shot overfitting during incremental stages, while overlooking base-stage overfitting caused by unconstrained training on abundant base-class data, which limits the transferability of learned segmentation capability to novel classes. Therefore, we propose a Transferable Base Learning (TBL) framework to mitigate base-stage overfitting. Specifically, TBL maintains a class-shared primitive pool and consists of three key components. First, the Primitive-guided Transferable Adapter (PTA) introduces primitive-modulated adapters into the image encoder, encouraging it to rely on class-generic knowledge for dense adaptation. Additionally, we reformulate semantic decoding as similarity refinement and further propose the Multi-source Similarity Aggregation (MSA) module to aggregate similarity representations from three complementary branches, providing stable and class-generic inputs for the decoder. Finally, the Competitive Similarity Decoder (CSD) explicitly models inter-class competition in the similarity space to produce more discriminative predictions. Extensive experiments on PASCAL VOC and MS COCO demonstrate that our method achieves state-of-the-art performance on both base and novel classes.
\end{abstract}

\begin{links}
    \link{Code}{https://github.com/Sparkling-Water/TBL}
\end{links}

\begin{figure}[t]
    \centering
    \includegraphics[width=0.99\linewidth]{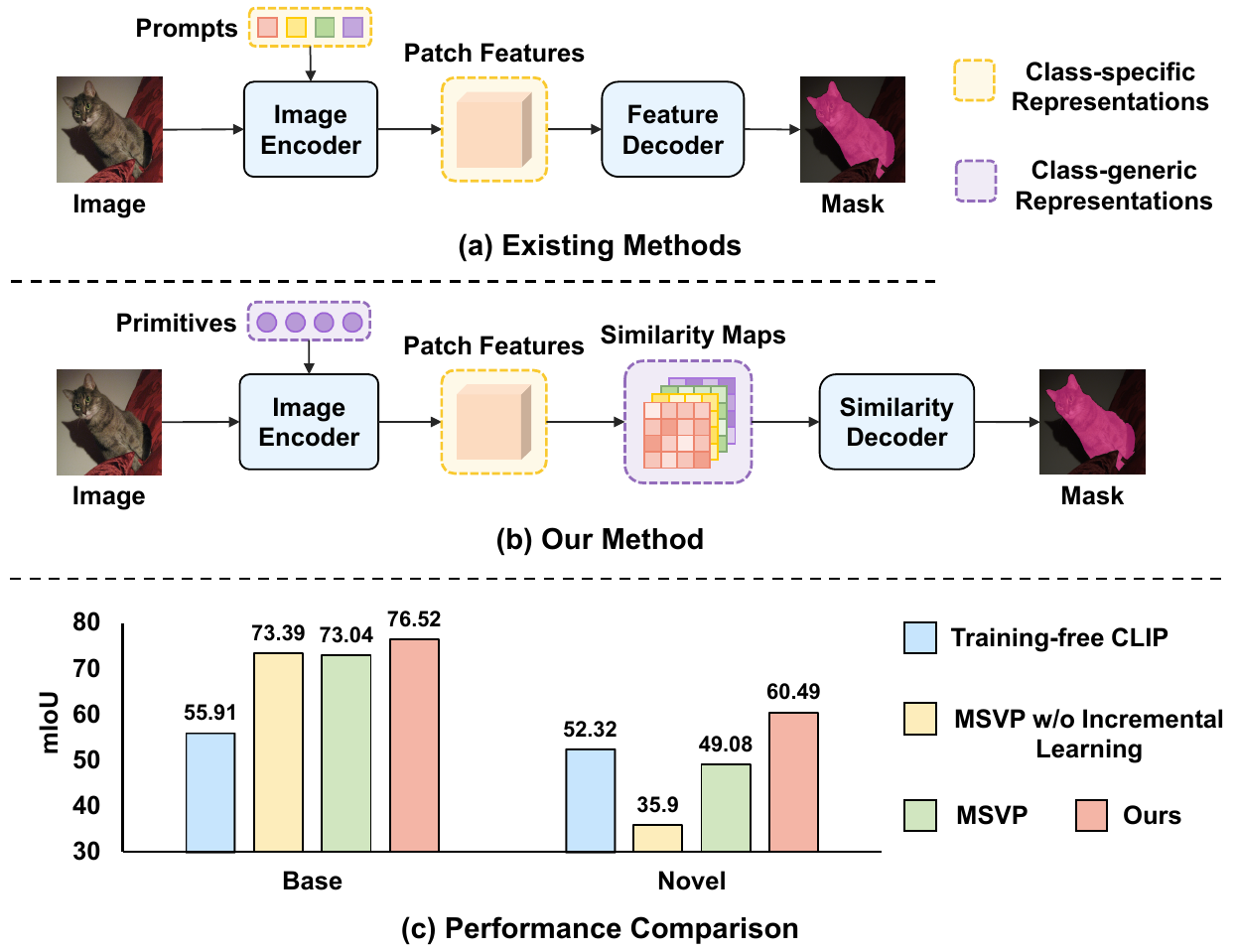}
    \caption{Comparison of existing methods and ours. (a) Existing methods perform unconstrained base-stage training, driving model parameters toward base-class-specific patterns and resulting in poor generalization on novel classes. (b) Our method utilizes class-generic representations to drive parameter updates, enabling the learned segmentation capability to transfer to novel classes. (c) Performance on base and novel classes shows existing methods exhibit base-stage overfitting.}
    \label{fig:motivation}
\end{figure}

\section{Introduction}
Traditional semantic segmentation models \cite{cheng2022masked,yu2024embedding,fu2025segman} are typically trained on a fixed set of semantic categories with abundant pixel-level annotations, assuming an unchanged label space after deployment. Consequently, when new categories emerge, they require extensive pixel-level annotations and complete retraining to extend their segmentation capability. This time-consuming and labor-intensive process limits their real-world applicability. To address this, Incremental Few-Shot Semantic Segmentation (IFSS) has been proposed \cite{cermelli2021prototype}. It first initializes the model using sufficient annotated samples from base classes, and then continually extends its segmentation capability to novel classes using only a few annotated samples per class, while preserving performance on previously learned classes.

Existing IFSS methods expand the label space from base to novel classes through classifier weight imprinting \cite{cermelli2021prototype,shan2024organizing} or prototype-based metrics \cite{shi2022incremental,zhou2024advancing}. Building upon this, they employ strategies such as knowledge distillation \cite{cermelli2021prototype}, prototype enhancement \cite{shi2022incremental,zhou2024advancing}, and background modeling \cite{shan2023incremental,shan2024organizing} to tackle catastrophic forgetting of old classes and few-shot overfitting on novel classes during incremental stages. Recently, several methods \cite{zhou2024advancing,wan2025incremental,li2026toward} have introduced vision-language models (VLMs) into IFSS, leveraging their stable semantic priors learned from large-scale image-text pairs to better mitigate forgetting and overfitting. Despite achieving significant gains, these methods, like early IFSS methods, mainly address incremental-stage challenges while overlooking base-stage overfitting caused by unconstrained training on abundant base-class data.

Specifically, VLMs such as CLIP \cite{radford2021learning} are pretrained via global image-text contrastive alignment, which captures stable global semantics but insufficient local discriminability over image patches \cite{bai2025self,wang2025declip}. To this end, existing IFSS methods fine-tune VLMs on abundant base-class samples and introduce decoders for dense prediction. However, unconstrained base learning makes the learnable parameters heavily driven by base-class features, limiting their transferability to novel classes, \textit{i.e.}, introducing base-stage overfitting. As shown in Fig. \ref{fig:motivation}(c), when the state-of-the-art method MSVP \cite{wan2025incremental} performs only base learning, its performance on base classes significantly improves compared to training-free CLIP \cite{lan2024clearclip}, but it suffers a notable performance drop on novel classes, revealing the existence of base-stage overfitting. Although the incremental stage allows fine-tuning with novel-class samples, their extreme scarcity is insufficient to correct the novel-class bias, leaving novel-class performance still inferior to that of training-free CLIP.

To address this issue, we propose a Transferable Base Learning (TBL) framework. The core idea is to guide base learning using class-generic representations, thereby preventing the learnable parameters from being directly driven by base-class features. Specifically, TBL consists of three key modules and maintains a class-shared primitive pool that represents generic visual concepts. First, the Primitive-guided Transferable Adapter (PTA) introduces adapters modulated by primitives into the attention blocks of the CLIP image encoder. Unlike class-specific prompt tuning or unconstrained fine-tuning, PTA encourages the model to rely on reusable primitives for dense adaptation, thereby facilitating generalization to novel classes. Second, we replace class-specific semantic features with class-generic similarity representations as decoder inputs, shifting the decoder objective from semantic decoding to similarity refinement. To this end, we propose a Multi-source Similarity Aggregation (MSA) module that computes patch-wise class similarities from three complementary branches (\textit{i.e.}, language features, visual prototypes, and primitives) and aggregates them into a unified multi-source similarity representation for stable decoder input. Finally, we design a Competitive Similarity Decoder (CSD), which explicitly models inter-class competition in the similarity space, achieving more discriminative and robust pixel-wise predictions.
Our contributions are as follows:
\begin{itemize}
\item We are the first to focus on the base-stage overfitting in IFSS. We propose the PTA to encourage the model to rely on reusable primitives for dense adaptation, thereby avoiding learning base-class-specific segmentation patterns and improving the transferability of base learning.
\item We reformulate semantic decoding as class-generic similarity refinement, mitigating decoder overfitting. Accordingly, we propose the MSA and CSD modules to construct multi-source similarity representations and explicitly model inter-class competition in the similarity space.
\item Extensive experiments show that our method consistently outperforms current state-of-the-art IFSS methods on both base and novel classes.
\end{itemize}

\section{Related Works}
\subsection{Incremental Few-shot Learning}
Incremental Few-shot Learning (IFL) aims to continually learn novel classes from only a few annotated samples while retaining the knowledge acquired from base classes. Existing IFL methods mainly improve the task from different perspectives, including representation learning \cite{zhou2022forward,oh2024closer,zhao2025attraction}, prototype optimization \cite{wang2023few,xue2025feature}, prompt learning \cite{liu2024few,jiang2025revisiting}, and incremental parameter updating \cite{akyurek2021subspace,kim2023warping,shi2025lark}. Recent works \cite{chen2025enhancing,yan2026semantic,sinha2026quantized} focus on effectively utilizing the rich multimodal priors provided by vision-language models to further improve performance. However, these methods are designed for image classification and cannot be directly applied to pixel-wise prediction.

\subsection{Few-shot Semantic Segmentation}
Few-shot Semantic Segmentation (FSS) aims to segment novel-class objects in query images using only a few annotated support images. Early FSS methods represent target classes with global \cite{fan2022self,sun2026bridging} or local \cite{yang2020prototype,li2021adaptive,sun2026hierarchical} prototypes and perform segmentation by measuring the similarity between query features and class prototypes. To alleviate the loss of spatial details caused by prototype computation, matching-based methods \cite{peng2023hierarchical,xu2023self,xu2024eliminating} establish pixel-level correspondences between support and query features to better exploit support information. Recently, several methods \cite{zhang2024bridge,park2025foreground,sun2026training,gu2026reasoning} have introduced vision foundation models to enhance feature representations. Except for prototype-based methods, which can be naturally extended to incremental learning through prototype expansion, most FSS methods rely solely on support annotations for binary segmentation and therefore cannot simultaneously segment both base and novel classes.

\begin{figure*}[t]
\centering
    \includegraphics[width=0.96\linewidth]{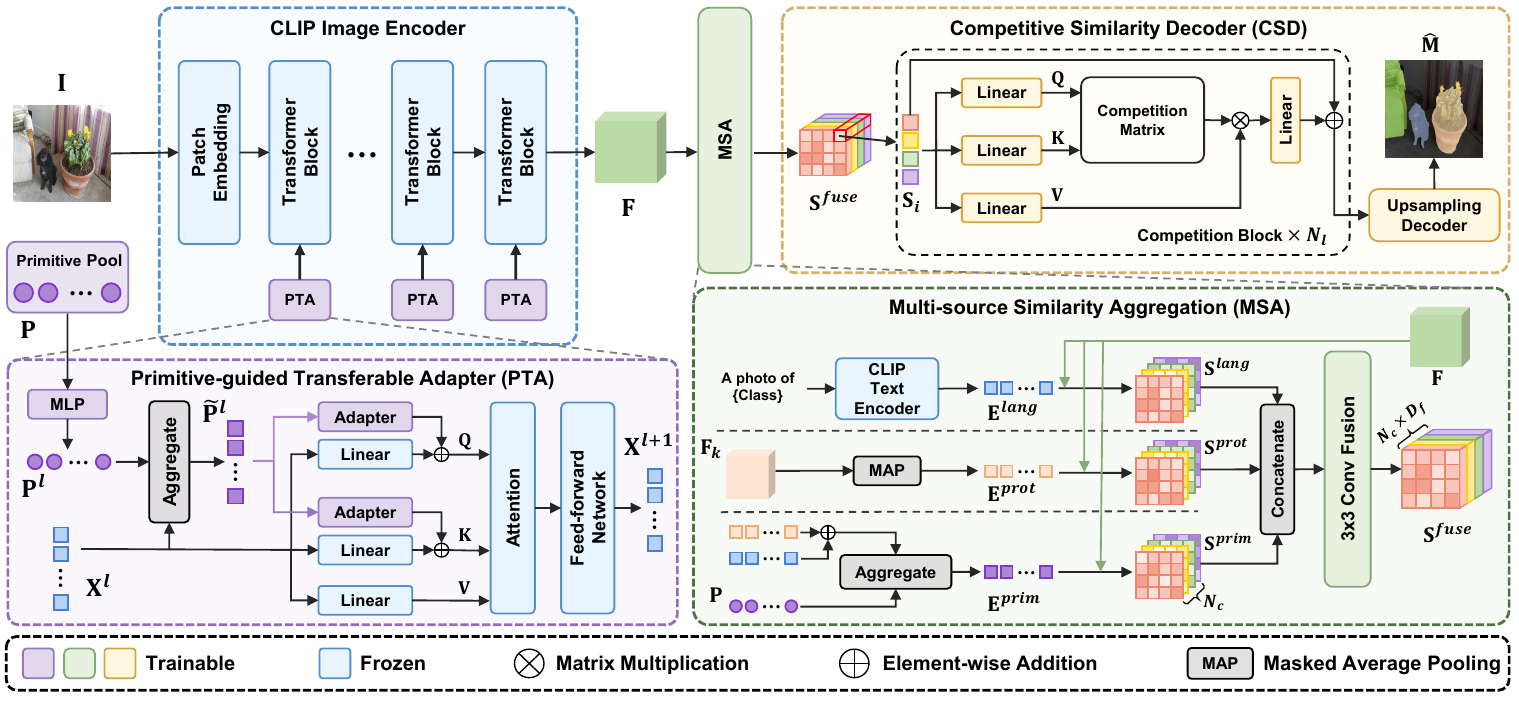}
    \caption{Overview of our method. First, the input image is fed into the CLIP image encoder equipped with PTA in its attention blocks to extract patch features. Subsequently, MSA computes and fuses patch-wise similarities from three complementary branches. Finally, CSD explicitly models inter-class competition in the similarity space and decodes the fused representation into the final prediction. We optimize trainable parameters only during the base stage and expand novel-class representations for the three branches in MSA during incremental stages.}
    \label{fig:framework}
\end{figure*}

\subsection{Incremental Few-shot Semantic Segmentation}
IFSS enables models to continuously learn to segment novel classes using only a few samples while retaining knowledge of old classes. Existing IFSS methods expand the segmentation capability to novel classes via classifier weight imprinting \cite{cermelli2021prototype,shan2024organizing} or prototype-based metrics \cite{shi2022incremental,zhou2024advancing}, focusing primarily on catastrophic forgetting of old classes and few-shot overfitting of novel classes during incremental stages. They employ knowledge distillation to preserve old-class knowledge \cite{cermelli2021prototype} or introduce additional information to enhance prototypes \cite{shi2022incremental,zhou2024advancing}, thereby mitigating few-shot overfitting. In addition, some methods \cite{shan2023incremental,shan2024organizing} model the background class to alleviate feature confusion between base and novel classes. Recent methods \cite{zhou2024advancing,wan2025incremental,li2026toward} introduce the semantic priors of vision-language models into IFSS. They primarily center on stable language features and fine-tune the image encoder with annotated samples to adapt to incremental segmentation. However, these methods focus on incremental-stage challenges while performing unconstrained base learning. In contrast, we emphasize transferable learning during the base stage to mitigate base-class overfitting.

\section{Methodology}
\subsection{Task Definition}
The IFSS task consists of a base stage $S_0$ followed by $T$ incremental stages $\{S_1,...,S_T\}$. In the base stage, the model is trained on a large-scale dataset $\mathcal{D}_0=\{(\mathbf{I}_0^i,\mathbf{M}_0^i)\}_{i=1}^{N_0}$ with base class set $\mathcal{C}_0$, where $N_0$ denotes the number of training samples, $\mathbf{I}$ and $\mathbf{M}$ represent training images and their corresponding masks. At the $t$-th incremental stage, only a $K$-shot dataset $\mathcal{D}_t=\{(\mathbf{I}_t^i,\mathbf{M}_t^i)\}_{i=1}^{N_t}$ with novel class set $\mathcal{C}_t$ is available, where $N_t=K|\mathcal{C}_t|$, indicating that each novel class contains only $K$ annotated training samples, and $\mathcal{C}_i \cap \mathcal{C}_j = \emptyset$ for $i \neq j$. During incremental stages, data from previous stages are unavailable. After the $t$-th stage, the model is evaluated on all encountered classes $\mathcal{C}^{(t)}=\bigcup_{i=0}^{t} \mathcal{C}_i$.

\subsection{Method Overview}
The overall architecture of our proposed Transferable Base Learning (TBL) is illustrated in Fig. \ref{fig:framework}. TBL maintains a class-shared primitive pool to represent generic visual concepts and consists of three key components: Primitive-guided Transferable Adapter (PTA), Multi-source Similarity Aggregation (MSA), and Competitive Similarity Decoder (CSD). First, the input image is fed into a frozen CLIP image encoder to extract patch features. Within this encoder, PTA introduces primitive-modulated adapters into each attention block to enhance local discriminability. MSA then computes patch-wise class similarities using language features, visual prototypes, and primitives, respectively, and aggregates them into a unified multi-source similarity representation. Finally, CSD takes the fused similarity representation as input, explicitly models inter-class competition in the similarity space, and decodes it to generate the final predictions.

During the base stage, we optimize all learnable parameters outside the CLIP encoder. During incremental stages, we keep all parameters frozen and compute language features, visual prototypes, and class-relevant primitive representations for each novel class.

\subsection{Primitive-guided Transferable Adapter}
Although CLIP acquires strong semantic generalization via global image-text alignment, its patch features lack the local discriminability essential for dense prediction. While fine-tuning the image encoder with abundant base-class data mitigates this issue, it also biases learnable parameters toward base-class features, reducing transferability to novel classes. To address this, we maintain a primitive pool $\mathbf{P}\in \mathbb{R}^{N_p\times D}$ to represent generic visual concepts reusable across categories and utilize them to modulate the adaptation of the image encoder, where $N_p$ is the number of primitives and $D$ is the feature dimension of multimodal space.

Inspired by \cite{wang2025declip,lan2024proxyclip}, the query (Q) and key (K) features in the attention blocks of the image encoder typically define spatial or semantic relationships, whereas the value (V) features contain semantic content. Therefore, we freeze all CLIP parameters and insert adapters into the Q and K projection layers in each attention block to enhance its dense prediction capability.

Specifically, for a given input image $\mathbf{I}$, let $\mathbf{X}^l\in\mathbb{R}^{N_t\times C}$ denote the input tokens to the $l$-th layer of the image encoder, where $N_t$ is the number of tokens and $C$ is the visual feature dimension. We first project the shared primitives into the feature space of each layer:
\begin{equation}
    \mathbf{P}^l=\psi^l(\mathbf{P})\in\mathbb{R}^{N_p\times C},
\end{equation}
where $\psi^l$ is a single-layer MLP. Then, we dynamically aggregate primitive representations based on the semantic correlation between each visual token and the primitives:
\begin{equation}
\label{eq:aggregate}
    \tilde{\mathbf{p}}_{i}^{l}=\sum_{j=1}^{N_p}a_{ij}^{l}\mathbf{p}_{j}^{l}, \quad a_{ij}^{l}=\frac{\exp(\operatorname{cosine}(\mathbf{x}_{i}^{l},\mathbf{p}_{j}^{l}))}{\sum_{n}\exp(\operatorname{cosine}(\mathbf{x}_{i}^{l},\mathbf{p}_{n}^{l}))},
\end{equation}
where $\mathbf{x}_{i}^{l}$ and $\mathbf{p}_{j}^{l}$ denote the $i$-th visual token and the $j$-th primitive at the $l$-th layer, respectively, and $\tilde{\mathbf{p}}_{i}^{l}$ denotes the primitive representation semantically relevant to $\mathbf{x}_{i}^{l}$.

Finally, the projections of Q and K are modified as follows:
\begin{equation}
    \mathbf{Q}^l=\phi_q^l(\mathbf{X}^l)+\psi_q^l(\tilde{\mathbf{P}}^l), \quad \mathbf{K}^l=\phi_k^l(\mathbf{X}^l)+\psi_k^l(\tilde{\mathbf{P}}^l),
\end{equation}
where $\phi_q^l$ and $\phi_k^l$ represent the original Q and K projection layers, respectively, while $\psi_q^l$ and $\psi_k^l$ denote the corresponding primitive-guided adapters, implemented by a single linear layer with the LoRA \cite{hu2022lora} structure. The aggregated primitive representations are injected into Q and K features through residual adapters, enabling relationship modeling among visual tokens to rely on generic visual concepts rather than base-class-specific patterns.

To prevent different primitives from collapsing into similar representations, we normalize all primitives and introduce a diversity regularization:
\begin{equation}
    \mathcal{L}_{div}=\frac{1}{N_p(N_p-1)}\sum_{i\neq j}(\mathbf{p}_i^{\top}\mathbf{p}_j)^2.
\end{equation}
This regularization encourages the primitive pool to cover complementary visual concepts, providing a richer combinatorial basis for representing novel classes.

\subsection{Multi-source Similarity Aggregation}
Existing IFSS decoders directly take semantic features as input, which tend to learn base-class-specific feature distributions during base learning. Since similarity representations encode patch-wise class confidences rather than class-specific semantics, they naturally serve as class-generic representations. Therefore, we replace the decoder input with similarity representations, reformulating semantic decoding as similarity refinement. As a single class representation provides limited information, we construct patch-wise similarities from three complementary sources, namely language features, visual prototypes, and primitives, and aggregate them into a unified multi-source similarity representation.

Specifically, the visual tokens extracted by the image encoder are projected into the multimodal space, and the [CLS] token is removed to obtain the patch features $\mathbf{F}\in\mathbb{R}^{(H\times W)\times D}$, where $H$ and $W$ denote the spatial height and width of features, respectively. Given a class representation $\mathbf{E}\in\mathbb{R}^{N_c\times D}$, we compute the patch-wise class similarity map $\mathbf{S}\in\mathbb{R}^{(H\times W)\times N_c}$ as follows:
\begin{equation}
\label{eq:similarity}
    \mathbf{S}(i,c)=\frac{\exp(\operatorname{cosine}(\mathbf{F}(i),\mathbf{E}(c)))}{\sum_{n}\exp(\operatorname{cosine}(\mathbf{F}(i),\mathbf{E}(n)))},
\end{equation}
where $N_c$ is the number of classes, $i$ denotes the spatial coordinate, and $c$ denotes the class index.

\subsubsection{Language Branch.}
We use the frozen CLIP text encoder to extract language features as stable class semantic priors. Specifically, we feed pre-defined CLIP text templates into the text encoder to generate language features for each foreground class, obtaining the foreground language representations $\mathbf{E}^{fg}\in \mathbb{R}^{N_{fg} \times D}$. Following MSVP \cite{wan2025incremental}, we pre-define multiple potential background classes and average their corresponding language features to derive the background language representation $\mathbf{E}^{bg}\in \mathbb{R}^{1 \times D}$. Finally, these features are concatenated to form the complete language representation $\mathbf{E}^{lang}=[\mathbf{E}^{bg};\mathbf{E}^{fg}]\in\mathbb{R}^{N_c\times D}$.

\subsubsection{Prototype Branch.}
Visual prototypes provide class-specific appearance information, complementing the local details missing from language features. Specifically, the prototype $\mathbf{E}^{prot}(c)\in\mathbb{R}^{1 \times D}$ for class $c$ is computed by averaging all patch features belonging to this class:
\begin{equation}
    \mathbf{E}^{prot}(c)=\frac{1}{N_s}\sum_{k=1}^{N_s}\frac{\sum_{i=1}^{HW}\mathbf{F}_k(i)\mathbb{I}(\mathbf{M}_k(i)=c)}{\sum_{i=1}^{HW}\mathbb{I}(\mathbf{M}_k(i)=c)},
\end{equation}
where $N_s$ is the number of annotated samples of class $c$, $\mathbf{F}_k$ and $\mathbf{M}_k$ are the patch features and the ground-truth mask of the $k$-th sample, respectively, and $\mathbb{I}$ is the indicator function.

During base training, base-class prototypes are computed online from the previous batch and recomputed using all training samples after training. During the incremental stage, novel-class prototypes are computed from their few annotated samples. The base and novel prototypes together form the visual representation $\mathbf{E}^{prot}\in\mathbb{R}^{N_c\times D}$.

\subsubsection{Primitive Branch.}
Since the quality of visual prototypes relies heavily on annotated samples, they are often biased in few-shot settings. We further leverage the well-learned primitives to construct more stable visual representations for each class. Specifically, we combine language features and visual prototypes to obtain the initial class representations $\mathbf{E}^{init}=\mathbf{E}^{lang}+\mathbf{E}^{prot}\in\mathbb{R}^{N_c\times D}$. Following Eq. \ref{eq:aggregate}, we then dynamically aggregate relevant primitives for each initial class representation, yielding the class-specific primitive representations $\mathbf{E}^{prim}\in\mathbb{R}^{N_c\times D}$.

Using Eq. \ref{eq:similarity}, we compute the class similarity maps $\mathbf{S}^{lang}$, $\mathbf{S}^{prot}$, and $\mathbf{S}^{prim}$ from $\mathbf{E}^{lang}$, $\mathbf{E}^{prot}$, and $\mathbf{E}^{prim}$, respectively. These maps are then concatenated to form the multi-source similarity map $\mathbf{S}^{mul}\in\mathbb{R}^{(H\times W)\times N_c\times3}$. Finally, for each class $c$, we project its corresponding multi-source similarity map $\mathbf{S}^{mul}(:,c)$ into a unified similarity space:
\begin{equation}
    \mathbf{S}^{fuse}(:,c)=\psi_{f}(\mathbf{S}^{mul}(:,c))\in\mathbb{R}^{(H\times W)\times D_f},
\end{equation}
where $\psi_f$ denotes a $3\times3$ convolutional layer, $D_f$ denotes the dimension of fused similarity features, and $\mathbf{S}^{fuse}\in\mathbb{R}^{(H\times W)\times N_c\times D_f}$ is the unified similarity representation containing the fused multi-source information. Note that although each similarity representation corresponds to a class, the class dimension serves only as an interchangeable index rather than encoding class-specific semantic patterns.

\subsection{Competitive Similarity Decoder}
After MSA, each class is represented by a multi-source similarity feature. However, similarities of different classes are still modeled independently, lacking explicit inter-class interactions. While some related works \cite{cho2024cat,xie2024sed} employ attention mechanisms to aggregate information across classes, such relation modeling focuses on information exchange rather than the mutually exclusive nature inherent in semantic segmentation: a pixel’s support for one class should simultaneously suppress other classes. This issue is particularly prominent in IFSS, as the label space continually expands during incremental stages, causing semantically similar old and novel classes to compete for the same pixel. Therefore, we explicitly model competitive relationships among different classes for the same pixel, generating more discriminative similarity features.

Specifically, for any spatial location $i$, its corresponding similarity tokens are denoted as $\mathbf{S}_i=\mathbf{S}^{fuse}(i,:)\in\mathbb{R}^{N_c\times D_f}$. We first project $\mathbf{S}_i$ into query, key, and value features:
\begin{equation}
    \mathbf{Q}_i=\psi_q^d(\mathbf{S}_i),\quad
    \mathbf{K}_i=\psi_k^d(\mathbf{S}_i),\quad
    \mathbf{V}_i=\psi_v^d(\mathbf{S}_i),
\end{equation}
where $\psi_q^d$, $\psi_k^d$, and $\psi_v^d$ are linear projection layers. Then, we construct an anti-symmetric class competition matrix $\mathbf{A}_i$:
\begin{equation}
\mathbf{A}_i=\tanh\left(\frac{\mathbf{Q}_i\mathbf{K}_i^{\top}-\mathbf{K}_i\mathbf{Q}_i^{\top}}{\sqrt{D_f}}\right)\in\mathbb{R}^{N_c\times N_c}.
\end{equation}
By construction, $\mathbf{A}_i(m,n)=-\mathbf{A}_i(n,m)$ for any pair of classes $m$ and $n$. Consequently, when class $m$ enhances the competitive response of class $n$, class $n$ exerts an equal amount of suppression on class $m$. This enables class enhancement and suppression to be modeled in a unified manner. Moreover, $\mathbf{A}_i(c,c)=0$, ensuring that each class receives competition only from other classes.

Finally, we aggregate information from other classes using $\mathbf{A}_i$ and residually update the similarity feature of each class:
\begin{equation}
    \mathbf{\tilde{S}}_i=\mathbf{S}_i+\psi_o\left(\mathbf{A}_i\mathbf{V}_i\right),
\end{equation}
where $\psi_o$ denotes the linear projection layer. As a result, each class response is no longer refined independently but is dynamically updated through inter-class competition, explicitly resolving prediction conflicts between similar classes.

We stack $N_l$ competition blocks to progressively obtain more discriminative similarity features $\mathbf{\tilde{S}}$. Subsequently, $\mathbf{\tilde{S}}$ is decoded by two convolutional upsampling modules, each consisting of one transposed convolution followed by two convolution layers, to gradually recover spatial resolution and propagate spatial context. Finally, a segmentation head maps the similarity features of each class to its prediction logits, and the predicted mask $\mathbf{\hat{M}}$ is generated by selecting the maximum response along the class dimension.

\subsection{Loss Function}
The model is trained only during the base stage. Following previous works \cite{wan2025incremental,zhou2023zegclip}, we employ focal loss \cite{lin2017focal} and dice loss \cite{milletari2016v} for model supervision. The segmentation loss is formulated as:
\begin{equation}
    \mathcal{L}_{seg}=\operatorname{Dice}(\mathbf{\hat{M}},\mathbf{M})+\operatorname{Focal}(\mathbf{\hat{M}},\mathbf{M}).
\end{equation}
Finally, the total loss function is $\mathcal{L}=\mathcal{L}_{seg}+\lambda\mathcal{L}_{div}$, where $\lambda=0.1$ is the weight parameter.

\begin{table*}[t]
    \centering
    \setlength{\tabcolsep}{5.4pt}
    \resizebox{\textwidth}{!}{
    \begin{tabular}{cl|ccc|ccc|ccc|ccc|ccc|ccc}
        \toprule
        \rule{0pt}{2ex}
        & \multirow{3}*{Methods} & \multicolumn{9}{c|}{PASCAL VOC} & \multicolumn{9}{c}{MS COCO} \\
        \cline{3-20}
        \rule{0pt}{2.5ex}
        & & \multicolumn{3}{c|}{1-shot} & \multicolumn{3}{c|}{2-shot} & \multicolumn{3}{c|}{5-shot} & \multicolumn{3}{c|}{1-shot} & \multicolumn{3}{c|}{2-shot} & \multicolumn{3}{c}{5-shot} \\
        & & \multicolumn{1}{c}{Base} & \multicolumn{1}{c}{Novel} & \multicolumn{1}{c|}{HM} & \multicolumn{1}{c}{Base} & \multicolumn{1}{c}{Novel} & \multicolumn{1}{c|}{HM} & \multicolumn{1}{c}{Base} & \multicolumn{1}{c}{Novel} & \multicolumn{1}{c|}{HM} & \multicolumn{1}{c}{Base} & \multicolumn{1}{c}{Novel} & \multicolumn{1}{c|}{HM} & \multicolumn{1}{c}{Base} & \multicolumn{1}{c}{Novel} & \multicolumn{1}{c|}{HM} & \multicolumn{1}{c}{Base} & \multicolumn{1}{c}{Novel} & \multicolumn{1}{c}{HM} \\
        \midrule
        \multirow{4}{*}{\rotatebox[origin=c]{90}{FSS}} &
        AMP & 58.6 & 14.5 & 23.2 & 58.4 & 16.3 & 25.5 & 57.1 & 17.2 & 26.4 & 36.6 & 7.9 & 13.1 & 36.0 & 9.2 & 14.6 & 33.2 & 11.0 & 16.5 \\
        & SPN & 49.8 & 8.1 & 13.9 & 56.4 & 10.4 & 17.6 & 61.6 & 16.3 & 25.8 & 40.3 & 8.7 & 14.3 & 41.7 & 12.5 & 19.2 & 41.4 & 18.2 & 25.3 \\
        & SSP & 49.8 & 14.1 & 22.0 & 49.9 & 16.8 & 25.1 & 50.1 & 19.0 & 27.6 & 38.6 & 8.3 & 13.7 & 38.8 & 9.4 & 15.1 & 38.8 & 11.9 & 18.2 \\
        & IFA & 48.0 & 15.7 & 23.7 & 48.2 & 19.3 & 27.6 & 48.0 & 20.8 & 29.0 & 40.1 & 7.7 & 12.9 & 40.3 & 10.3 & 16.4 & 39.9 & 11.5 & 17.9 \\
        \midrule
        \multirow{4}{*}{\rotatebox[origin=c]{90}{IFL}} &
        SubReg & 55.4 & 13.2 & 21.3 & 56.7 & 12.7 & 20.8 & 59.7 & 13.5 & 22.0 & 38.4 & 8.0 & 13.2 & 39.5 & 10.1 & 16.0 & 40.0 & 10.3 & 16.4 \\
        & Const & 58.4 & 12.1 & 20.0 & 61.3 & 13.4 & 22.0 & 62.2 & 17.2 & 27.0 & 39.0 & 8.2 & 13.6 & 40.6 & 11.4 & 17.8 & 41.1 & 11.3 & 17.7 \\
        & FACT & 57.0 & 14.6 & 23.2 & 57.4 & 15.1 & 23.9 & 58.8 & 15.2 & 24.2 & 37.9 & 8.6 & 14.0 & 38.9 & 11.7 & 18.0 & 39.4 & 12.3 & 18.7 \\
        & BiMC & 47.4 & 43.8 & 45.5 & 47.9 & 45.3 & 46.6 & 48.4 & 46.2 & 47.3 & 28.2 & 25.0 & 26.5 & 28.2 & 25.6 & 26.8 & 28.6 & 28.1 & 28.3\\
        \midrule
        \multirow{6}{*}{\rotatebox[origin=c]{90}{IFSS}} & 
        PIFS & 64.1 & 16.9 & 26.7 & 65.2 & 23.7 & 34.8 & 64.5 & 27.5 & 38.6 & 40.4 & 10.4 & 16.6 & 40.1 & 13.1 & 19.8 & 41.1 & 18.3 & 25.3 \\
        & OINet & 66.1 & 18.0 & 28.3 & 66.3 & 25.2 & 36.5 & 66.4 & 28.2 & 39.6 & 41.4 & 11.7 & 18.2 & 41.5 & 14.4 & 21.4 & 41.5 & 19.7 & 26.7 \\
        & CaLNet & \underline{74.2} & 17.4 & 28.2 & \underline{74.4} & 26.1 & 38.6 & \underline{74.7} & 30.1 & 42.9 & 48.4 & 10.6 & 17.4 & 48.5 & 13.4 & 21.0 & 48.6 & 18.6 & 26.9 \\
        & SRAA & 66.4 & 18.8 & 29.3 & 65.1 & 26.4 & 37.6 & 64.3 & 28.7 & 39.7 & 40.7 & 11.3 & 17.7 & 40.5 & 15.2 & 22.1 & 41.0 & 19.7 & 26.6 \\
        & MSVP & 73.0 & \underline{49.1} & \underline{58.7} & 73.2 & \underline{52.2} & \underline{60.9} & 73.4 & \underline{58.1} & \underline{64.9} & \underline{48.9} & \underline{25.6} & \underline{33.6} & \underline{48.5} & \underline{28.1} & \underline{35.5} & \underline{48.6} & \underline{32.4} & \underline{38.9} \\
        & iFSS-Diff & 67.1 & 35.4 & 46.3 & 67.1 & 45.8 & 54.4 & 67.1 & 57.0 & 61.6 & 41.2 & 16.6 & 23.6 & 41.2 & 22.3 & 28.9 & 41.2 & 28.6 & 33.7 \\
        \midrule
        & \textbf{Ours} & \textbf{76.5} & \textbf{60.5} & \textbf{67.6} & \textbf{76.7} & \textbf{62.1} & \textbf{68.7} & \textbf{76.7} & \textbf{63.2} & \textbf{69.3} & \textbf{49.0} & \textbf{35.9} & \textbf{41.4} & \textbf{49.0} & \textbf{38.3} & \textbf{43.0} & \textbf{49.1} & \textbf{39.4} & \textbf{43.7} \\
        \bottomrule
    \end{tabular}}
    \caption{Comparison with previous methods on PASCAL VOC and MS COCO. The best and second-best results are highlighted in \textbf{bold} and \underline{underlined}, respectively.}
    \label{tab:performance}
\end{table*}

\section{Experiments}
\subsection{Datasets and Evaluation}
Following previous works \cite{cermelli2021prototype,wan2025incremental}, we conduct experiments on PASCAL VOC 2012 \cite{everingham2011pascal} and MS COCO \cite{caesar2018coco,lin2014microsoft}. We use 15 of the 20 classes in VOC and 60 of the 80 classes in COCO as base classes, with the remaining 5 and 20 classes serving as novel classes, respectively. We divide each dataset into 4 folds, with 5 classes per fold for VOC and 20 classes per fold for COCO, and use each fold in turn as the novel-class set. For each split, the model is first trained on base classes and then incrementally extends to novel classes over 5 steps with 1 novel class per step on VOC and 4 steps with 5 novel classes per step on COCO. We report results under the 1-, 2-, and 5-shot settings by averaging multiple runs with different randomly sampled novel-class images. We use three metrics based on the mean Intersection over Union (mIoU) to evaluate the performance: mIoU on base classes (mIoU-B), mIoU on novel classes (mIoU-N), and the Harmonic Mean (HM) of the two.

\subsection{Implementation Details}
Following \cite{wan2025incremental}, we adopt CLIP-ViT/B-16 \cite{dosovitskiy2020image} as the backbone. During the base stage, the backbone is frozen, while the adapters and decoder are trainable. We use AdamW \cite{loshchilov2017decoupled} as the optimizer with $\beta_1=0.9$, $\beta_2=0.9$, a weight decay of 0.01, an initial learning rate of $2\times10^{-4}$, and a polynomial learning rate schedule with linear warmup. The model is trained for 10k iterations on VOC and 20k iterations on COCO, with a batch size of 4. During the incremental stages, all model parameters remain frozen, and multi-source class representations for novel classes are constructed by the MSA module. The number of primitives $N_p$ is set to 256, and the number of competition blocks $N_l$ is set to 2. All experiments are conducted on a single NVIDIA GeForce RTX 4090 GPU.

\begin{figure}[t]
\centering
    \includegraphics[width=0.99\linewidth]{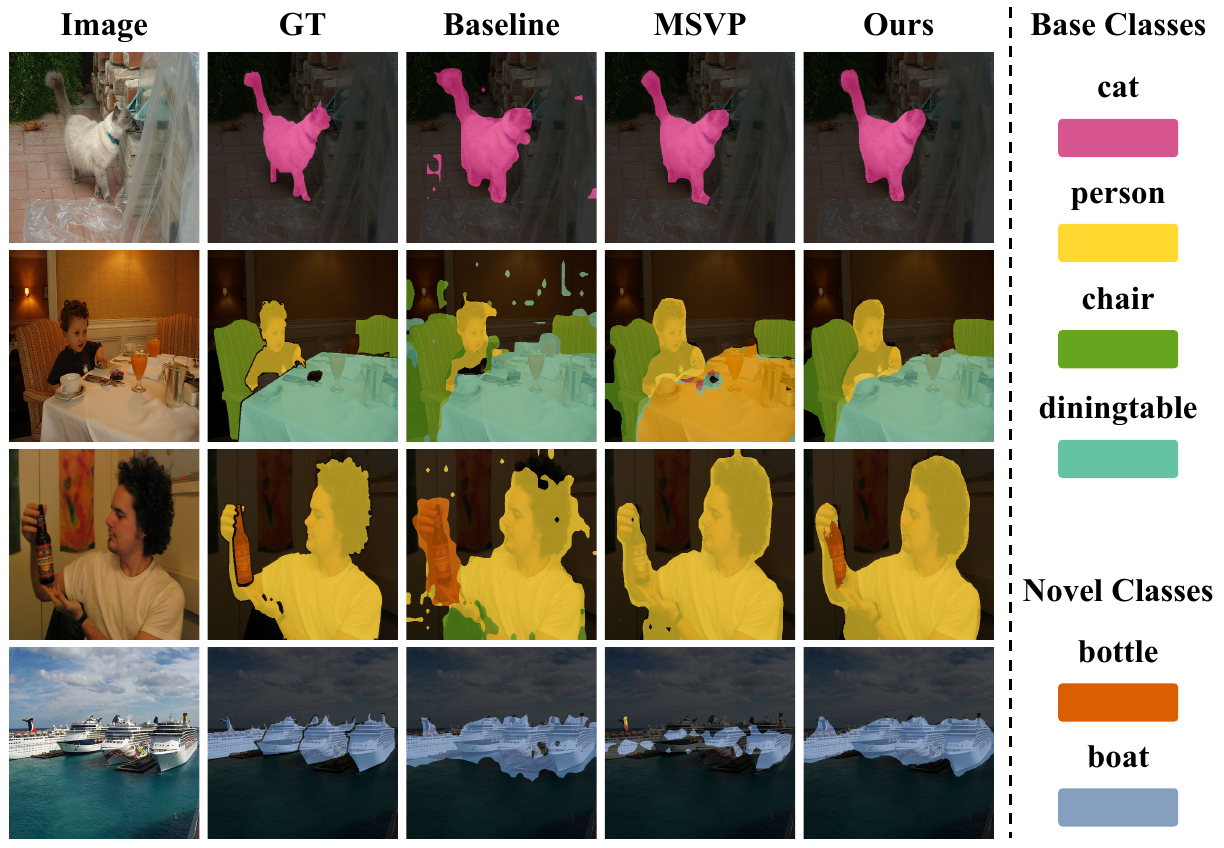}
    \caption{Qualitative comparison of the baseline, MSVP, and our method on PASCAL VOC.}
    \label{fig:result}
\end{figure}

\begin{table}[t]
    \centering
    \begin{tabular}{ccc|ccc}
        \toprule
        PTA & CSD & MSA & mIoU-B & mIoU-N & HM\\
        \midrule
        $\times$ & $\times$ & $\times$ & 55.91 & 52.32 & 54.06 \\
        \checkmark & $\times$ & $\times$ & 65.41 & 54.35 & 59.37 \\
        $\times$ & \checkmark & $\times$ & 62.30 & 55.49 & 58.70 \\
        \checkmark & \checkmark & $\times$ & 73.49 & 57.02 & 64.22 \\
        \checkmark & \checkmark & \checkmark & \textbf{76.52} & \textbf{60.49} & \textbf{67.57} \\ 
        \bottomrule
    \end{tabular}
    \caption{Ablation study on each proposed component.}
    \label{tab:component}
\end{table}

\subsection{Comparison with State-of-the-art Methods}
We compare our TBL with existing methods, including FSS methods (AMP \cite{siam2019amp}, SPN \cite{xian2019semantic}, SSP \cite{fan2022self}, IFA \cite{nie2024cross}), IFL methods (SubReg \cite{akyurek2021subspace}, Const \cite{hersche2022constrained}, FACT \cite{zhou2022forward}, BiMC \cite{chen2025enhancing}), and IFSS methods (PIFS \cite{cermelli2021prototype}, OINet \cite{shan2024organizing}, CaLNet \cite{shan2023incremental}, SRAA \cite{zhou2024advancing}, MSVP \cite{wan2025incremental}, iFSS-Diff \cite{li2026toward}).

As shown in Tab. \ref{tab:performance}, our method achieves new state-of-the-art performance under all settings on both datasets, demonstrating its effectiveness. Moreover, our method shows particularly prominent advantages on novel classes. Specifically, on VOC, our method outperforms the state-of-the-art MSVP by 11.4$\%$, 9.9$\%$, and 5.1$\%$ in mIoU-N under the 1-, 2-, and 5-shot settings, respectively. On COCO, the corresponding improvements over MSVP are 10.3$\%$, 10.2$\%$, and 7.0$\%$. These results confirm that our transferable base learning successfully prevents base-stage overfitting and significantly enhances generalization to novel classes.

\begin{table}[!t]
    \centering
    \begin{tabular}{c|ccc}
        \toprule
        Methods & mIoU-B & mIoU-N & HM\\
        \midrule
        Freeze & 55.91 & 52.32 & 54.06 \\
        Full Fine-tuning & \textbf{69.38} & 14.23 & 23.62 \\
        Prompt Learning & 64.63 & 37.79 & 47.69 \\
        PTA (Ours) & 65.41 & \textbf{54.35} & \textbf{59.37} \\
        \bottomrule
    \end{tabular}
    \caption{Effects of different encoder fine-tuning strategies.}
    \label{tab:finetuning}
\end{table}

\subsection{Ablation Studies}
\subsubsection{Effects of each component.}
As shown in Tab. \ref{tab:component}, we conduct 1-shot ablation studies to validate the effectiveness of each proposed component. The baseline applies the frozen CLIP model to segmentation as in \cite{lan2024clearclip}. PTA guides dense adaptation of the image encoder using reusable primitives, improving mIoU-B, mIoU-N, and HM by 9.5$\%$, 2.03$\%$, and 5.31$\%$, respectively. CSD takes class-generic similarity representations as input and models inter-class competition in the similarity space, yielding gains of 6.39$\%$, 3.17$\%$, and 4.64$\%$ in mIoU-B, mIoU-N, and HM, respectively. Moreover, PTA provides more accurate similarity representations, while CSD effectively refines them, resulting in complementary effects and further gains. Finally, MSA constructs robust class representations using information from three complementary branches, further improving mIoU-B, mIoU-N, and HM by 3.04$\%$, 3.47$\%$, and 3.35$\%$, respectively.

\subsubsection{Encoder fine-tuning strategies.}
We compare different encoder fine-tuning strategies under the 1-shot setting, with results reported in Tab. \ref{tab:finetuning}. While full fine-tuning of the CLIP image encoder significantly improves base-class performance, it severely degrades performance on novel classes. Prompt learning \cite{wan2025incremental} keeps the original encoder frozen, but the introduced class-specific prompts exhibit poor generalization to novel classes, with mIoU-N remaining notably below that of the frozen CLIP. In contrast, our PTA introduces adapters guided by class-generic knowledge, improving performance on both base and novel classes.

\begin{table}[!t]
    \centering
    \begin{tabular}{c|ccc}
        \toprule
        Methods & mIoU-B & mIoU-N & HM\\
        \midrule
        w/o Decoder & 65.41 & 54.35 & 59.37 \\
        MSVP & 69.88 & 35.46 & 47.05 \\
        Similarity Decoder & 70.80 & 55.27 & 62.08 \\
        CAT-Seg & 72.62 & 55.47 & 62.90 \\
        CSD (Ours) & \textbf{73.49} & \textbf{57.02} & \textbf{64.22} \\
        \bottomrule
    \end{tabular}
    \caption{Effects of different decoder.}
    \label{tab:decoder}
\end{table}

\subsubsection{Effects of different decoder.}
We compare different decoders under the 1-shot setting, as shown in Tab. \ref{tab:decoder}. MSVP \cite{wan2025incremental} takes semantic features as decoder inputs, resulting in decoder parameters overfitting to base classes and substantially degrading mIoU-N. Simply decoding similarity representations through two upsampling modules improves both mIoU-B and mIoU-N, demonstrating the necessity of reformulating semantic decoding as similarity refinement. CAT-Seg \cite{cho2024cat} also decodes similarity representations and introduces a spatial-class dual aggregation module, but yields limited gains for IFSS. In contrast, our CSD adapts to the continually expanding class space by modeling inter-class competition, achieving more robust segmentation.

\subsubsection{Effects of each branch in MSA.}
As shown in Tab. \ref{tab:branch}, we evaluate the effectiveness of each MSA branch through ablations. The language branch (Lang.) provides a strong base through stable semantic priors, the prototype branch (Prot.) supplies essential appearance details, and the primitive branch (Prim.) constructs more stable representations using class-generic concepts. Sequentially adding these branches improves model performance, while fusing complementary information from all of them achieves the best results.

\begin{table}[!t]
    \centering
    \begin{tabular}{ccc|ccc}
        \toprule
        Lang. & Prot. & Prim. & mIoU-B & mIoU-N & HM\\
        \midrule
        \checkmark & $\times$ & $\times$ & 73.49 & 57.02 & 64.22 \\
        \checkmark & \checkmark & $\times$ & 75.47 & 58.10 & 65.66 \\
        \checkmark & \checkmark & \checkmark & \textbf{76.52} & \textbf{60.49} & \textbf{67.57} \\ 
        \bottomrule
    \end{tabular}
    \caption{Ablation study of different branches in MSA.}
    \label{tab:branch}
\end{table}

\begin{figure}[t]
\centering
    \includegraphics[width=0.99\linewidth]{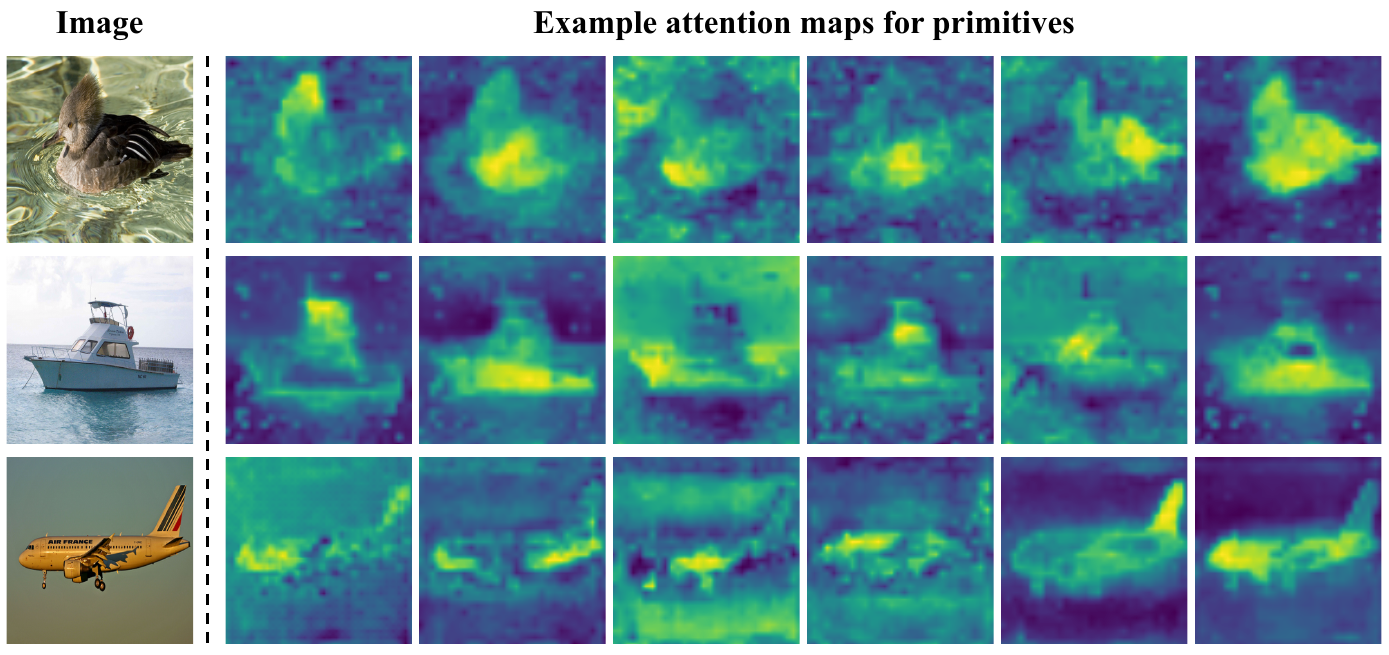}
    \caption{Visualization of primitives demonstrates that they represent class-generic visual concepts.}
    \label{fig:primitive}
\end{figure}

\begin{table}[!t]
    \centering
        \begin{tabular}{c|ccccc}
            \toprule
            Method & Params (M) & FLOPs (G) & FPS & HM\\
            \midrule
            MSVP & 244.43 & 255.23 & 24.37 & 58.71 \\
            Ours & \textbf{154.96} & \textbf{152.60} & \textbf{74.96} & \textbf{67.57} \\
            \bottomrule
        \end{tabular}
    \caption{Model efficiency and segmentation performance after all incremental stages on PASCAL VOC.}
    \label{tab:efficiency}
\end{table}

\subsection{Analysis and Visualizations}
\subsubsection{Qualitative results.}
Fig. \ref{fig:result} presents some qualitative results on PASCAL VOC. The baseline coarsely localizes objects of both base and novel classes but produces poor segmentation quality, indicating that the frozen CLIP model provides strong semantic priors yet lacks local discriminability within images. MSVP \cite{wan2025incremental} performs well on base classes but struggles to segment novel-class objects, intuitively revealing base-stage overfitting in existing methods. In contrast, our method effectively mitigates base-stage overfitting and achieves high-quality segmentation on both base and novel classes.

\subsubsection{Visualization of primitives.}
To investigate the visual content represented by the primitives, we compute the cosine similarity between patch features and their relevant primitives to generate spatial attention maps. As shown in Fig. \ref{fig:primitive}, these primitives do not focus on entire object regions of specific classes but typically attend to different object parts (\textit{e.g.}, the head, wings, and feathers of a bird), indicating that they encode fine-grained visual concepts shared across classes.

\subsubsection{Model efficiency.}
After completing all incremental stages on PASCAL VOC, we compare our model efficiency with the state-of-the-art MSVP \cite{wan2025incremental} in terms of the number of parameters, computational complexity (FLOPs), and inference speed (FPS). All experiments are conducted on an NVIDIA GeForce RTX 4090 GPU. As shown in Tab. \ref{tab:efficiency}, MSVP relies on both DINOv2 \cite{oquab2024dinov2} and CLIP image encoders, resulting in a more complex architecture. In contrast, our method achieves both superior model efficiency and segmentation performance with a single image encoder.

Please refer to the appendix for more ablation studies, hyperparameter analysis, stability analysis, and visualizations.

\section{Conclusion}
In this paper, we propose a TBL framework to mitigate base-stage overfitting in IFSS. Specifically, PTA introduces primitive-modulated adapters to encourage the image encoder to rely on class-generic knowledge for dense adaptation. MSA constructs similarity representations from three complementary branches, providing stable class-generic inputs to the decoder. In addition, CSD models inter-class competition to accommodate the expanding class space and produce more discriminative predictions. Extensive experiments demonstrate that our method effectively alleviates base-stage overfitting and achieves state-of-the-art performance across all settings on PASCAL VOC and MS COCO.

\section{Acknowledgments}
This work was supported in part by the National Natural Science Foundation of China under the Grants No. 62371235 and No. U25A20444, in part by the Key Research and Development Plan of Jiangsu Province under Grant No. BE2023008-2.

\small\bibliography{aaai2027}


\end{document}


\maketitle

\section{Ablation Studies}
We provide more ablation studies, including additional module designs and hyperparameter analysis experiments. Unless otherwise specified, all experiments are conducted under the 1-shot setting on PASCAL VOC.

\begin{table}[htb]
    \centering
    \setlength{\tabcolsep}{4.2pt}
    \begin{tabular}{ccc|ccc}
        \toprule
        Primitive & $\mathcal{L}_{div}$ & Projection & mIoU-B & mIoU-N & HM\\
        \midrule
        $\times$ & $\times$ & $\times$ & \textbf{67.03} & 32.06 & 43.37 \\
        \checkmark & $\times$ & $\times$ & 63.10 & 47.91 & 54.47 \\
        \checkmark & \checkmark & $\times$ & 64.15 & 53.17 & 58.15 \\
        \checkmark & \checkmark & \checkmark & 65.41 & \textbf{54.35} & \textbf{59.37} \\ 
        \bottomrule
    \end{tabular}
    \caption{Ablation study on each component in PTA.}
    \label{tab:pta_component}
\end{table}

\subsection{Effects of Each Component in PTA}
We conduct ablation studies to validate the effectiveness of each design within PTA, as shown in Tab. \ref{tab:pta_component}. When using the original tokens $\mathbf{X}^l$ as adapter inputs, the model achieves high performance on base classes but experiences a significant drop on novel classes, indicating that the adapter parameters still suffer from base-stage overfitting. Introducing primitives as adapter inputs enables the adapter parameters to be optimized based on class-generic visual concepts, substantially improving generalization to novel classes, with mIoU-N and HM increased by 15.85$\%$ and 11.10$\%$, respectively. Further incorporating the primitive diversity regularization $\mathcal{L}_{div}$ leads to additional improvements on novel classes, demonstrating that the diversity constraint encourages the primitive pool to capture complementary visual concepts and provide a richer compositional basis for novel classes. Finally, projecting the primitives into the feature space of each encoder layer bridges the gap between primitives and layer-specific features, further improving performance on both base and novel classes.

\begin{table}[htb]
    \centering
    \begin{tabular}{cccc|ccc}
        \toprule
        Q & K & V & Others & mIoU-B & mIoU-N & HM\\
        \midrule
        $\times$ & $\times$ & $\times$ & $\times$ & 55.91 & 52.32 & 54.06 \\
        \checkmark & $\times$ & $\times$ & $\times$ & 60.91 & 53.42 & 56.92 \\
        $\times$ & \checkmark & $\times$ & $\times$ & 60.75 & 52.82 & 56.51 \\
        $\times$ & $\times$ & \checkmark & $\times$ & 63.71 & 29.47 & 40.30 \\
        \checkmark & \checkmark & $\times$ & $\times$ & 65.41 & \textbf{54.35} & \textbf{59.37} \\
        \checkmark & $\times$ & \checkmark & $\times$ & 67.03 & 42.08 & 51.70 \\
        $\times$ & \checkmark & \checkmark & $\times$ & 67.37 & 42.73 & 52.29 \\
        \checkmark & \checkmark & \checkmark & $\times$ & 68.07	& 37.99 & 48.76 \\
        \checkmark & \checkmark & \checkmark & \checkmark & \textbf{69.01} & 34.24 & 45.77 \\
        \bottomrule
    \end{tabular}
    \caption{Ablation study on different adaptation locations in the CLIP image encoder.}
    \label{tab:parameter}
\end{table}

\subsection{Effects of Different Adaptation Locations}
As discussed in \cite{wang2025declip,lan2024proxyclip}, the query (Q) and key (K) features in the CLIP image encoder typically define spatial or semantic relationships, while the value (V) features mainly contain semantic content. Therefore, we further investigate the effects of adapting different encoder parameters, as shown in Tab. \ref{tab:parameter}. Generally, introducing adapters into more parameters further improves base-class performance. Adapting Q and K both improves novel-class performance, validating that optimizing Q and K effectively enhances the local discriminative ability of the CLIP image encoder. In contrast, adapting V leads to a significant degradation on novel classes, indicating that modifying V compromises the robust semantic priors learned from large-scale image-text pairs. Moreover, adapting other parameters also degrades novel-class generalization, suggesting that these parameters are associated with semantic content as well.

\begin{table}[htb]
    \centering
    \begin{tabular}{c|ccc}
        \toprule
        Inputs & mIoU-B & mIoU-N & HM\\
        \midrule
        Visual Feature & \textbf{67.03} & 32.06 & 43.37 \\
        Text Attribute & 64.78 & 50.82 & 56.96 \\
        Primitive & 65.41 & \textbf{54.35} & \textbf{59.37} \\
        \bottomrule
    \end{tabular}
    \caption{Ablation study on different adapter inputs in PTA.}
    \label{tab:adapter_input}
\end{table}

\subsection{Effects of Different Adapter Inputs}
As shown in Tab. \ref{tab:adapter_input}, we conduct ablation studies to investigate the effects of different adapter inputs in PTA. First, using the visual features $\mathbf{X}^l$ as adapter inputs causes the adapter parameters to overfit during the base stage. Considering that fine-grained class descriptions contain abundant class-shared information, we leverage Large Language Models (LLMs) \cite{achiam2023gpt} to generate multiple attribute descriptions for each class and extract the corresponding attribute features using the CLIP text encoder. The results show that using text attribute features as adapter inputs partially alleviates base-stage overfitting. We attribute this to the fact that, while text attributes provide class-generic information, the fine-grained attribute features extracted by the text encoder trained on global image-text pairs lack sufficient stability. In contrast, primitives can adaptively capture class-shared fine-grained concepts and achieve superior performance.

\begin{table}[htb]
    \centering
    \begin{tabular}{c|ccc}
        \toprule
        $N_l$ & mIoU-B & mIoU-N & HM\\
        \midrule
        0 & 70.80 & 55.27 & 62.08 \\
        1 & 72.21 & 56.03 & 63.10 \\
        2 & \textbf{73.49} & 57.02 & 64.22 \\
        3 & 73.40 & \textbf{57.16} & \textbf{64.27} \\
        \bottomrule
    \end{tabular}
    \caption{Ablation study on different numbers of competition blocks.}
    \label{tab:N_l}
\end{table}

\subsection{Effects of the Number of Competition Blocks $N_l$}
To investigate the effect of competition blocks, we conduct ablation studies on its number $N_l$, as shown in Tab. \ref{tab:N_l}. Introducing competition blocks to model inter-class competition improves performance on both base and novel classes, validating the effectiveness of competitive modeling for IFSS. The segmentation performance reaches a near-optimal level when $N_l$ is set to 2, whereas further increasing the number of blocks brings only marginal improvements. This indicates that two competition blocks are sufficient to fully exploit inter-class competition relationships.

\begin{table}[htb]
    \centering
    \begin{tabular}{c|ccc}
        \toprule
        Strategies & mIoU-B & mIoU-N & HM\\
        \midrule
        Feature Addition & 74.21 & 56.64 & 64.25 \\
        Feature Concatenation & 74.45 & 58.69 & 65.64 \\
        Similarity Addition & 75.86 & 58.97 & 66.36 \\
        Similarity Concatenation & \textbf{76.52} & \textbf{60.49} & \textbf{67.57} \\
        \bottomrule
    \end{tabular}
    \caption{Ablation study on different multi-branch fusion strategies in MSA.}
    \label{tab:fusion}
\end{table}

\subsection{Multi-branch Fusion Strategies}
We fuse information from three complementary branches to construct similarity representations and conduct ablation studies on different fusion strategies. Specifically, we compare feature-level early fusion and similarity-level late fusion, where both fusion operations include element-wise addition and channel-wise concatenation. As shown in Tab. \ref{tab:fusion}, late similarity fusion achieves better segmentation performance than fusing features before similarity computation. This demonstrates that late fusion better preserves the class similarity relationships from different branches, enabling the decoder to learn stronger similarity refinement capabilities. Moreover, channel-wise concatenation outperforms element-wise addition, indicating that concatenation retains more original information from each branch and enhances the decoder's ability to model complex class similarity relationships.

\begin{figure}[htb]
\centering
    \includegraphics[width=1.0\linewidth]{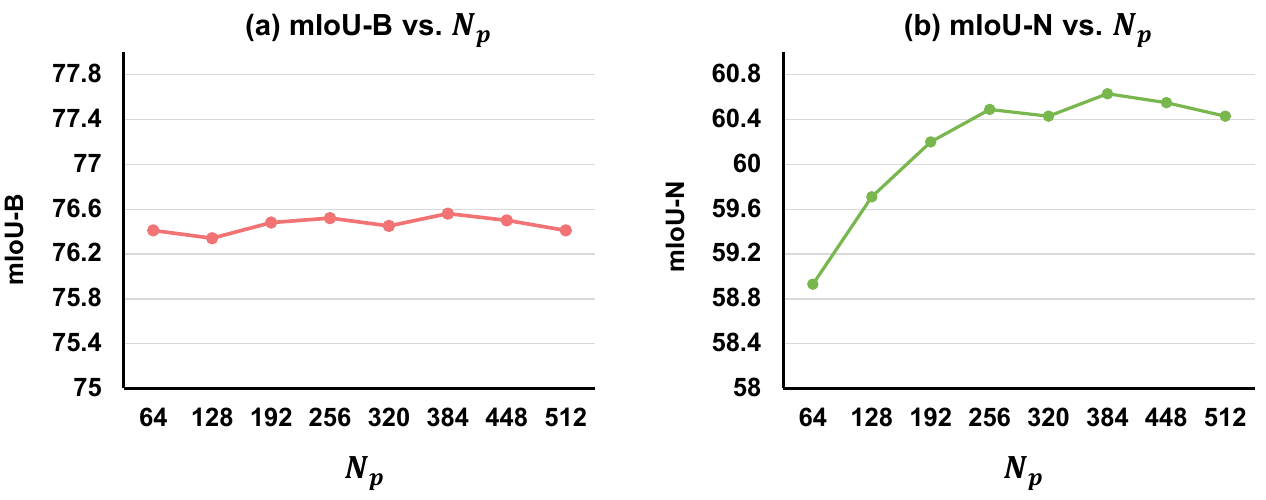}
    \caption{Hyperparameter analysis of the number of primitives. (a) The mIoU-B curve for different $N_p$. (b) The mIoU-N curve for different $N_p$.}
    \label{fig:param_np}
\end{figure}

\subsection{Effects of the Number of Primitives $N_p$}
As shown in Fig. \ref{fig:param_np}, we evaluate the model performance across different numbers of primitives. The base-class performance varies only slightly across different values of $N_p$, indicating that it is insensitive to the number of primitives. In contrast, the novel-class performance consistently improves as $N_p$ increases and saturates when $N_p$ reaches 256. This suggests that a larger number of primitives can encode richer class-generic visual concepts, while 256 primitives are sufficient to cover representative and complementary visual concepts.

\begin{figure}[htb]
\centering
    \includegraphics[width=1.0\linewidth]{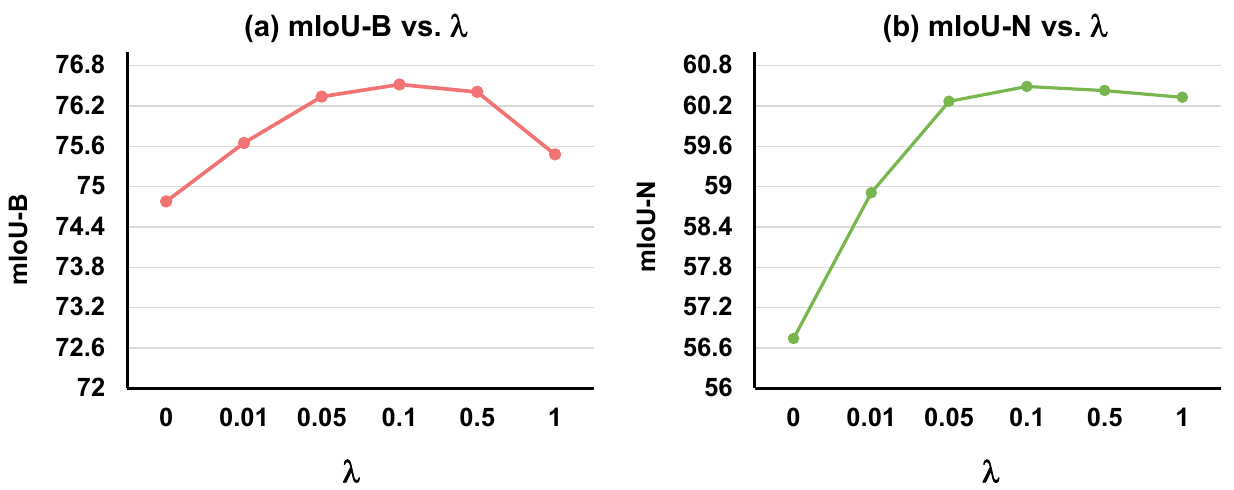}
    \caption{Hyperparameter analysis of the loss weight $\lambda$. (a) The mIoU-B curve for different $\lambda$. (b) The mIoU-N curve for different $\lambda$.}
    \label{fig:param_lambda}
\end{figure}

\subsection{Effects of the Loss Weight $\lambda$}
We set the loss weight $\lambda$ of $\mathcal{L}_{div}$ to different values to explore their effects and show the results in Fig. \ref{fig:param_lambda}. Incorporating $\mathcal{L}_{div}$ encourages the primitive pool to learn complementary visual concepts, providing a richer compositional basis for subsequent novel classes. When $\lambda$ lies within $[0.05, 0.5]$, the model achieves consistently near-optimal performance. However, further increasing $\lambda$ leads to performance degradation on both base and novel classes. We attribute this to an excessively large diversity regularization weight weakening the contribution of the segmentation loss and thus impairing the segmentation capability of the model.

\begin{table*}[t]
    \centering
    \setlength{\tabcolsep}{5pt}
    \resizebox{\textwidth}{!}{
    \begin{tabular}{l|c|ccc|ccc|ccc|ccc|ccc|c}
        \toprule
        \multirow{2}*{Methods} & \multicolumn{1}{c|}{Stage 0} & \multicolumn{3}{c|}{Stage 1} & \multicolumn{3}{c|}{Stage 2} & \multicolumn{3}{c|}{Stage 3} & \multicolumn{3}{c|}{Stage 4} & \multicolumn{3}{c|}{Stage 5} & \multirow{2}*{$\Delta \downarrow$}\\
        \cline{2-17}
        \rule{0pt}{2ex}
        & \multicolumn{1}{c|}{Base} & \multicolumn{1}{c}{Base} & \multicolumn{1}{c}{Novel} & \multicolumn{1}{c|}{HM} & \multicolumn{1}{c}{Base} & \multicolumn{1}{c}{Novel} & \multicolumn{1}{c|}{HM} & \multicolumn{1}{c}{Base} & \multicolumn{1}{c}{Novel} & \multicolumn{1}{c|}{HM} & \multicolumn{1}{c}{Base} & \multicolumn{1}{c}{Novel} & \multicolumn{1}{c|}{HM} & \multicolumn{1}{c}{Base} & \multicolumn{1}{c}{Novel} & \multicolumn{1}{c|}{HM} \\
        \midrule
        PFENet & 74.43 & 67.21 & 10.34 & 17.92 & 66.62 & 14.12 & 23.30 & 64.97 & 11.12 & 18.99 & 65.77 & 12.08 & 20.41 & 62.50 & 11.08 & 18.82 & 11.93 \\
        iFS-RCNN & 72.43 & 67.71 & 11.08 & 19.04 & 67.17 & 16.63 & 26.66 & 65.51 & 12.94 & 21.61 & 65.48 & 11.75 & 19.92 & 63.36 & 12.39 & 20.73 & 9.07 \\
        CAPL & 74.86 & 70.51 & 17.94 & 28.60 & 69.07 & 21.11 & 32.34 & 67.89 & 18.03 & 28.49 & 67.14 & 19.57 & 30.31 & 65.53 & 19.08 & 29.55 & 9.33 \\
        PIFS & 75.04 & 71.16 & 19.49 & 30.60 & 69.80 & 24.33 & 36.08 & 68.05 & 19.92 & 30.82 & 68.44 & 21.08 & 32.23 & 65.83 & 20.99 & 31.83 & 9.21 \\
        PKL &  75.49 & 72.93 &  24.60 &  36.79 &  71.21 &  29.32 &  41.54 &  70.76 &  25.75 &  37.76 &  69.98 &  26.11 &  37.88 &  68.40 & 27.28 & 39.00 & 7.09 \\
        FewCLIP & \textbf{79.39} & \underline{76.48} & \underline{39.63} & \underline{52.21} & \underline{76.20} & \underline{49.81} & \underline{60.24} & \underline{75.82} & \underline{56.32} & \underline{64.63} & \underline{75.80} & \underline{54.27} & \underline{63.25} & \underline{75.44} & \underline{51.62} & \underline{61.30} & 3.95 \\
        iFSS-Diff & 70.10 & 69.50 & 28.50 & 40.40 & 68.80 & 34.70 & 45.80 & 68.50 & 32.80 & 44.30 & 68.70 & 35.60 & 46.80 & 67.90 & 35.50 & 46.60 & \underline{2.20} \\
        \midrule
        \textbf{Ours} & \underline{77.54} & \textbf{77.43} & \textbf{62.32} & \textbf{69.06} & \textbf{77.41} & \textbf{66.84} & \textbf{71.74} & \textbf{77.22} & \textbf{67.56} & \textbf{72.07} & \textbf{76.94} & \textbf{65.10} & \textbf{70.53} & \textbf{76.52} & \textbf{60.49} & \textbf{67.57} & \textbf{1.02} \\
        \bottomrule
    \end{tabular}}
    \caption{Quantitative results across different stages under the 1-shot setting on PASCAL VOC. Results of previous methods are taken from FewCLIP \cite{liu2025probabilistic} and iFSS-Diff \cite{li2026toward}. The best and second-best results are highlighted in \textbf{bold} and \underline{underlined}, respectively. $\Delta$ indicates the drop in base-class performance from the initial stage to the final stage.}
    \label{tab:stage_performance}
\end{table*}

\begin{figure*}[t!]
    \centering
    \includegraphics[width=0.98\linewidth]{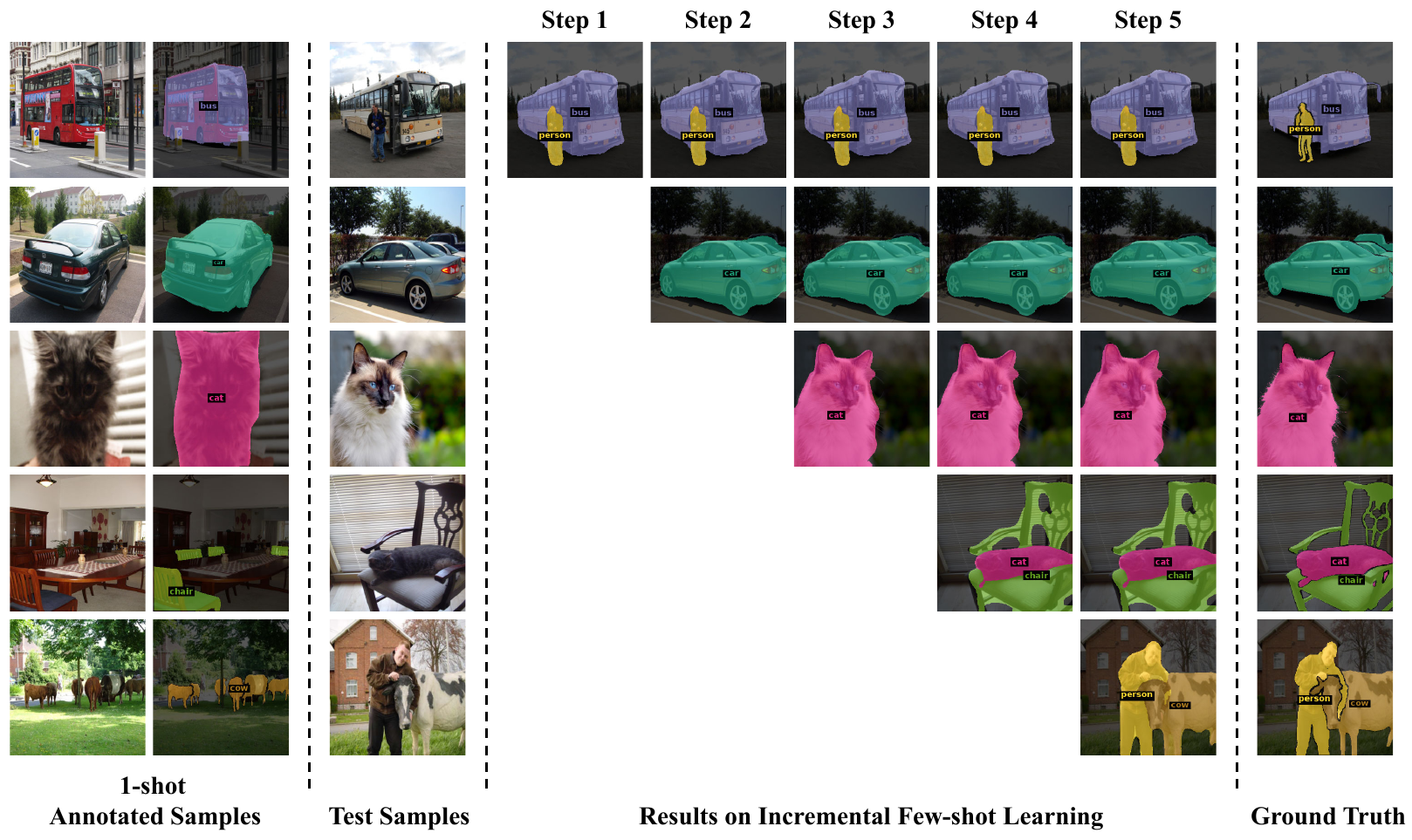}
    \caption{Step-by-step segmentation results of our method.}
    \label{fig:incremental_results}
\end{figure*}

\begin{figure*}[t!]
    \centering
    \includegraphics[width=\linewidth]{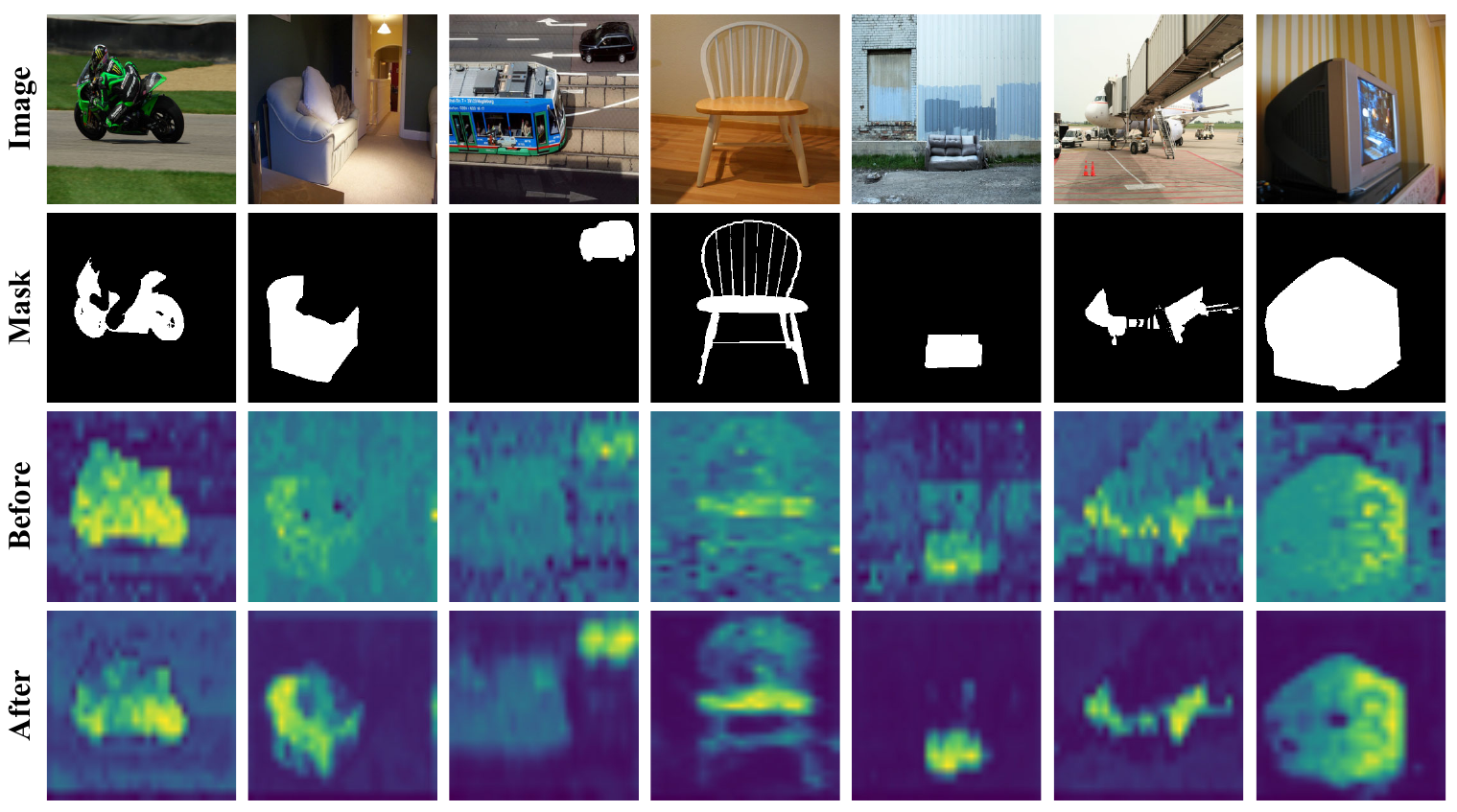}
    \caption{Class-wise heatmaps before and after the competition blocks demonstrate the effectiveness of inter-class competition modeling.}
    \label{fig:decoder}
\end{figure*}

\section{Quantitative Results Across Different Stages}
Some methods report stage-wise segmentation performance under the 1-shot setting on PASCAL VOC to quantify their ability to mitigate catastrophic forgetting. Specifically, these methods include PFENet \cite{tian2020prior}, iFS-RCNN \cite{nguyen2022ifs}, CAPL \cite{tian2022generalized}, PIFS \cite{cermelli2021prototype}, PKL \cite{huang2023prototypical}, FewCLIP \cite{liu2025probabilistic}, and iFSS-Diff \cite{li2026toward}. As summarized in Tab. \ref{tab:stage_performance}, we present the performance of our method under the same setting. Although our mIoU-B in the base stage is marginally lower than that of FewCLIP, our method outperforms all competitors in both mIoU-B and mIoU-N across all incremental stages.

First, our method leverages class-generic knowledge to guide model training, providing strong generalization to novel classes and achieving substantial improvements in mIoU-N over existing methods at each incremental stage. In addition, we freeze all parameters during incremental stages, effectively preventing catastrophic forgetting of base-class knowledge. Notably, our base-class performance drops by a mere 1.02$\%$ from the initial to the final stage. These results demonstrate the superiority of our method in both preserving base-class knowledge and adapting to novel classes.

\begin{table}[htb]
    \centering
    \begin{tabular}{c|c|cc}
        \toprule
        Dataset & Setting & mIoU-B & mIoU-N \\
        \midrule
        \multirow{3}*{VOC} & 1-shot & 76.52$\pm$0.27 & 60.49$\pm$0.61 \\
        & 2-shot & 76.70$\pm$0.13 & 62.14$\pm$0.36 \\
        & 5-shot & 76.72$\pm$0.08 & 63.20$\pm$0.31 \\
        \midrule
        \multirow{3}*{COCO} & 1-shot & 48.95$\pm$0.24 & 35.94$\pm$0.83 \\
        & 2-shot & 49.03$\pm$0.15 & 38.30$\pm$0.59 \\
        & 5-shot & 49.13$\pm$0.11 & 39.41$\pm$0.40 \\
        \bottomrule
    \end{tabular}
    \caption{Multi-run results with mean and standard deviation.}
    \label{tab:variance}
\end{table}

\begin{figure}[t!]
\centering
    \includegraphics[width=0.98\linewidth]{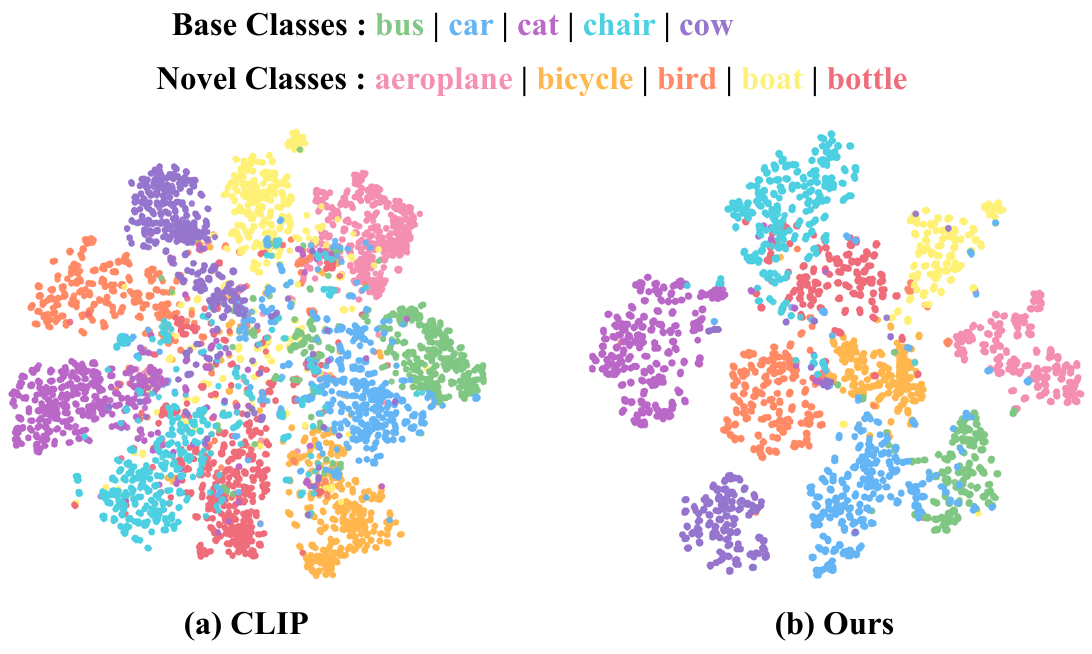}
    \caption{T-SNE visualization of feature distributions produced by the frozen CLIP and our method.}
    \label{fig:t-sne}
\end{figure}

\section{Stability Analysis}
To evaluate the stability of our method, we repeat each experiment with five randomly sampled annotated sets and report the mean and standard deviation of the results. Specifically, all metrics are presented in the format of mean $\pm$ standard deviation, where the mean represents the average performance over multiple runs and the standard deviation measures the performance variation caused by different annotated samples. As shown in Tab. \ref{tab:variance}, our method exhibits relatively small performance fluctuations across multiple runs, demonstrating its robustness under few-shot settings. Moreover, as the number of annotated samples for novel classes increases during incremental stages, the performance variation gradually decreases.

\section{Visualizations}
\subsection{Step-by-step Segmentation Results}
In Fig. \ref{fig:incremental_results}, we visualize the step-by-step segmentation results of our method for novel classes. Since our method keeps all parameters frozen during incremental stages, it effectively avoids catastrophic forgetting of old-class knowledge. Even after multiple incremental stages, our model consistently maintains accurate segmentation for previously learned classes. Furthermore, our model can accurately segment the objects of novel classes introduced at each stage, demonstrating its strong generalization and continual expansion capabilities for novel classes.

\subsection{Comparison of Feature Distributions}
We collect patch features from selected base and novel classes and visualize their distributions using t-SNE \cite{van2008visualizing}. As shown in Fig. \ref{fig:t-sne}(a), patch features extracted by the frozen CLIP image encoder exhibit substantial overlap across different classes, indicating insufficient local semantic discriminability. In contrast, as illustrated in Fig. \ref{fig:t-sne}(b), our method uses class-generic visual concepts to guide dense adaptation of the CLIP encoder, producing clearer inter-class separation for both base and novel classes.

\subsection{Visualization of Inter-class Competition Modeling}
To validate the effectiveness of modeling inter-class competition, we visualize the class-wise heatmaps obtained from similarity representations before and after the competition blocks. Specifically, given the similarity representation $\mathbf{S}\in\mathbb{R}^{(H\times W)\times N_c\times D}$, we average along the channel dimension $D$ to obtain the similarity maps $\mathbf{\bar{S}}\in\mathbb{R}^{(H\times W)\times N_c}$. Then, the similarity map of each class, $\mathbf{\bar{S}}_{c}=\mathbf{\bar{S}}(:,c)\in\mathbb{R}^{H\times W}$, is visualized as a heatmap. As shown in Fig. \ref{fig:decoder}, the similarity representations before the competition blocks exhibit limited inter-class discriminability with noticeable class confusion. In contrast, the similarity representations refined by the competition blocks show clearer class-wise discrimination, providing intuitive evidence for the effectiveness of inter-class competition modeling.

\bibliography{aaai2027}
